\documentclass[10pt,twocolumn,letterpaper]{article}
\usepackage{kotex}
\usepackage{etoc}
\usepackage{xr}

\usepackage{colortbl}
\definecolor{oursgray}{gray}{0.93}
\definecolor{cwcolor}{rgb}{0.88, 0.48, 0.37}

\usepackage{soul}

\definecolor{cwhlbg}{rgb}{0.99, 0.90, 0.87}
\sethlcolor{cwhlbg}

\usepackage[pagenumbers]{cvpr} %

\usepackage{multirow}

\newcommand{\method}{CoRAct\xspace}
\newcommand{\bench}{CoRActBench\xspace}

\makeatletter
\renewcommand{\paragraph}[1]{\par\if@nobreak\else\addvspace{\smallskipamount}\fi\noindent\textbf{#1}}
\makeatother

\usepackage{fancyvrb}   %
\newsavebox{\annobox}

\definecolor{cvprblue}{rgb}{0.21,0.49,0.74}
\usepackage[pagebackref,breaklinks,colorlinks,allcolors=cvprblue]{hyperref}

\def\confName{CVPR}
\def\confYear{2027}

\title{Timing Is Not Enough: Mitigating Concurrent Action Omission in Video Generation}

\author{%
Chaewon Park$^{1}$\quad
Sehwa Lee$^{1}$\quad
Jaeyeon Kang$^{2}$\quad
Kunhee Kim$^{3}$\quad
Kibeom Hong$^{1}$\\[0.3em]
{\normalsize $^{1}$Sookmyung Women's University\qquad $^{2}$CCK Solution\qquad $^{3}$KAIST}\\[0.4em]
{\normalsize \href{https://chaew0nii.github.io/chaewo0nii.github.io/coract/}{\texttt{Project Page}}}
}

\begin{document}
\etocdepthtag.toc{mtmain}
\twocolumn[{%
\renewcommand\twocolumn[1][]{#1}%
\maketitle
\begin{center}
  \centering
  \vspace{-1em}
  \includegraphics[width=0.85\textwidth]{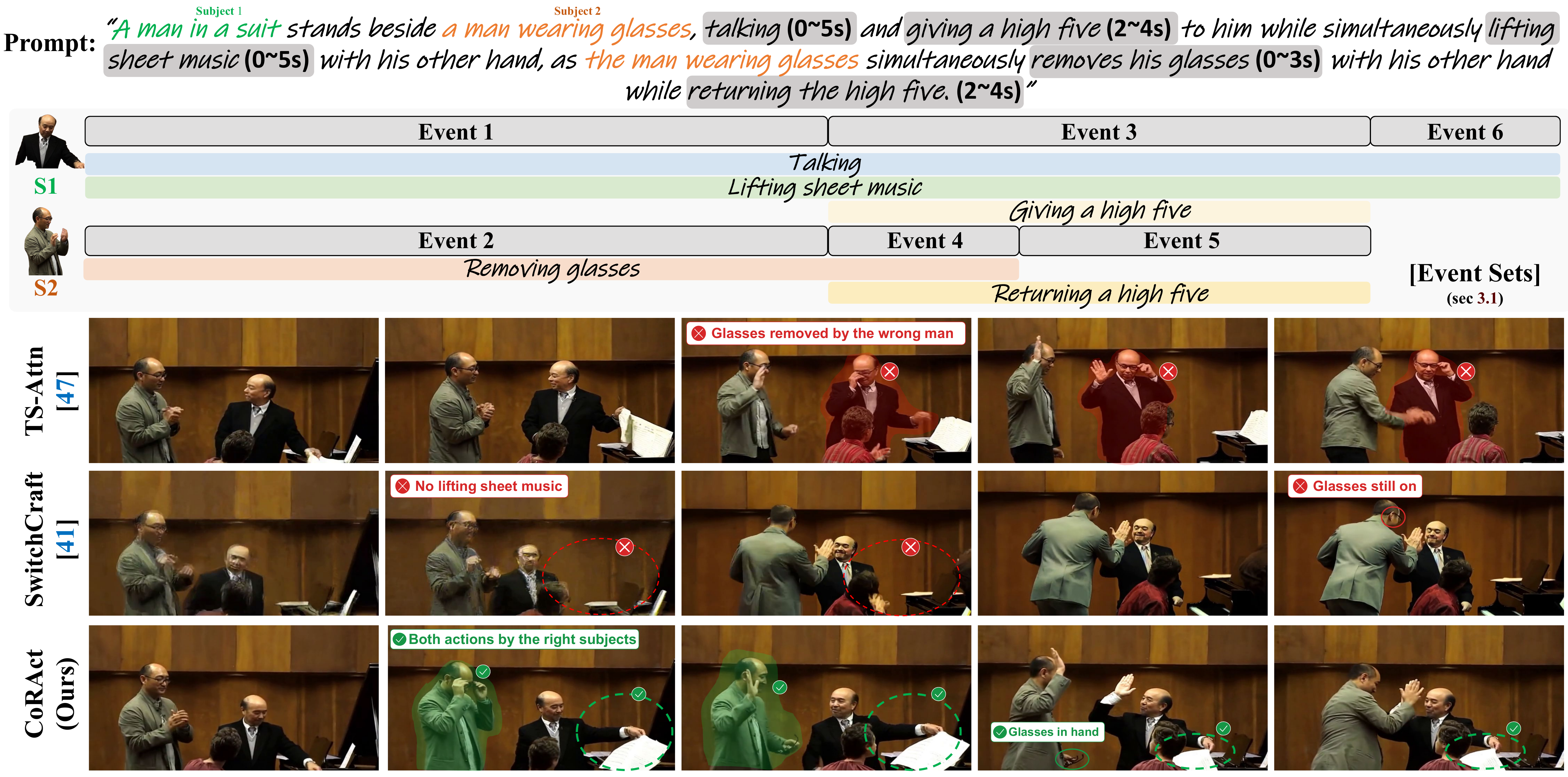}
  \vspace{-1em}
  \captionof{figure}{\textbf{Concurrent action omission.} Events 1 to 6 mark where the co-required actions of each subject change. Under temporal binding, an action is performed by the wrong subject (TS-Attn) or never appears in its interval (SwitchCraft), whereas CoRAct realizes the co-required actions on their designated subjects.}
  \label{fig:teaser}
\end{center}
\vspace{-0.5em}
}]

\begin{abstract}
Text-to-video prompts ask one subject to perform several actions at once. Temporal binding places each action at its requested time, but timing does not make an action appear: when actions overlap, many never appear or appear on the wrong subject. We trace this concurrent action omission to two causes. First, the text encoder mixes a subject's actions from different times, and separating them strips the subject of its actions. Second, simultaneous actions compete for attention at the subject. We propose \method, a training-free method that rotates each subject's text token toward its current actions and updates the latent so that all simultaneous actions are attended to at the subject. We also introduce \bench, which judges who performs each action and for how long. On three backbones, \method alone among training-free methods reduces actions that never appear, while improving event order in most settings.
\end{abstract}

\section{Introduction}
\label{sec:intro}
A rich prompt for video generation names several subjects, their actions, and when each action takes place~\citep{ho2022vdm,singer2023makeavideo,blattmann2023align,bartal2024lumiere,openai2024sora}. In Fig.~\ref{fig:teaser}, the man in the suit should keep talking and holding up sheet music while giving a high five, and the man on the left should remove his glasses while returning it. Such overlapping actions are common in real videos~\citep{shu2026tie,sigurdsson2016hollywood,gu2018ava,yeung2018every}. Realizing a rich prompt thus raises two distinct questions: when each action takes place, and whether its designated subject performs it as requested. The actions requested of one subject over the same interval form an \emph{event}. During the high five, for example, the event of the man in the suit contains three actions. Each subject thus goes through its own sequence of events, and an event can appear on time with one of its actions missing. Current video diffusion transformers~\citep{peebles2023dit,esser2024mmdit,wan2025wan,cogvideox,kong2024hunyuanvideo,polyak2025movie,zheng2024opensora,hacohen2024ltxvideo} often produce such videos even when the timing of each event is controlled~\citep{ICLR2026_64273027,Xu_2026_CVPR}: in Fig.~\ref{fig:teaser}, the sheet music is dropped or the wrong man removes his glasses. We call this failure \emph{concurrent action omission}: a requested action never appears in its interval, appears on another subject, or appears on its subject for only part of the interval.

Recent methods address the first question by binding each part of the prompt to a time interval~\citep{wu2025mint,shu2026tie,ICLR2026_64273027,Xu_2026_CVPR,chen2026prompt}, which has made sequential multi-event generation more reliable (Sec.~\ref{sec:related}). This temporal binding separates actions requested at different times, but not the actions of one event, since they share one interval. In short, it addresses the first question and leaves the second open. Omission has been studied in image generation, where an object or attribute named in the prompt is missing from the frame~\citep{Chefer2023AttendandExciteAS,Baek2026DiagnosingAC}. An omitted action is harder to diagnose, since an action unfolds over frames and the actions of an event overlap at the location of their subject. In video, why a requested action is not performed remains underexplored.

We investigate why requested actions are still omitted under temporal binding. Under temporal binding, many requested actions still never appear, and those that appear are often not sustained (Sec.~\ref{sec:binding}). It can reduce the actions that never appear, but many of them remain, and it does not reduce those that appear without being sustained (Sec.~\ref{sec:binding}). Since an action has to appear before it can be sustained, we focus on why requested actions never appear, and examine how the prompt is encoded and how the video attends to it. First, every frame reads the same encoded token of a subject, and inside the text encoder this token attends to the actions of its other events as much as to those of its current one. Cutting attention between events removes this mixing, but more actions then never appear (Sec.~\ref{sec:inter}). Each subject should therefore be anchored to its current event without cutting the context shared across events. Second, when one subject is asked to perform several actions at once, an action receives less attention at the subject than when it is requested alone, and the actions are seldom all realized (Sec.~\ref{sec:intra}). These actions should therefore be supported jointly at their subject.

Based on these findings, we propose \textbf{\method} (Co-Required Action realization), a training-free method that complements temporal binding and leaves the prompt and the backbone unchanged. For temporal binding, we use interval masking, which hides from each frame only the verbs of the actions not requested at that time, so the whole prompt is still encoded at once. On the text side, \method anchors each subject to its current event by rotating its encoded token toward the actions of that event, along the local response of the text encoder to these actions within the whole prompt. On the attention side, \method updates the latent during the early denoising steps so that the actions requested together are jointly attended to at their subject within their interval, with emphasis on the least attended action and frames. Unlike latent optimization for images~\citep{Chefer2023AttendandExciteAS,li2023divide,agarwal2023astar}, this objective is tied to the designated subject and the requested interval, so neither a single dominant action nor an action on another subject satisfies it.

We also conduct experiments on several video generative backbones~\citep{wan2025wan,cogvideox} with \bench, a benchmark we introduce to evaluate whether each action is performed as requested. \bench annotates an interval for every action and comprises a mixed split of events with concurrent actions and a sequential split of consecutive events. With these annotations, we design an evaluation protocol that determines who performs each action and over which frames, and it reports omission separately from the order of events. We validate this protocol against frame-level human annotation, where it agrees with an annotator about as often as two annotators agree with each other. In most settings, \method reduces omission compared with the unmodified backbones and makes more of the requested actions appear than existing training-free methods~\citep{ICLR2026_64273027,Xu_2026_CVPR} do, while it improves the order of events at a comparable visual quality. We extend \method to LongLive~\citep{ICLR2026_91a1610c} and SANA-Video~2.0~\citep{chen2026sanavideo20}, which differ from these backbones in generation order and text encoder, and it reduces omission on both.

\begin{figure*}[t]
  \centering
  \includegraphics[width=1.0\linewidth]{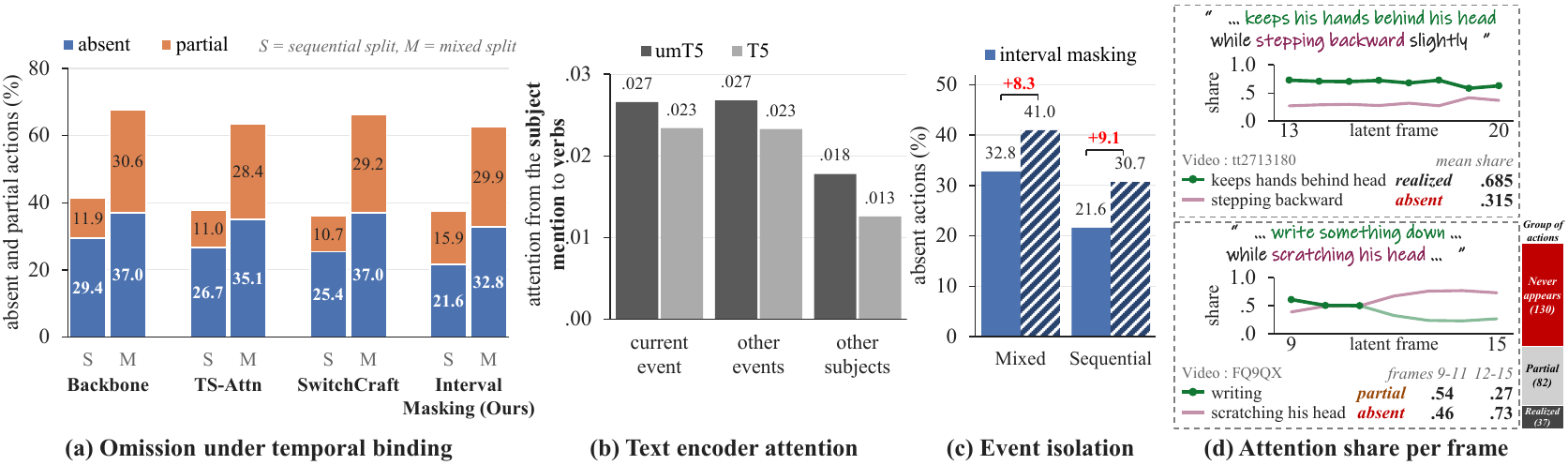}
  \vspace{-2em}
 \caption{Analysis on Wan2.2 TI2V-5B. (a) Absent and partial actions per binding method on the sequential (S) and mixed (M) splits. (b) Attention from a subject's first mention to the verbs of its current event, its other events, and other subjects. (c) Absent actions with events isolated in the encoder; red: significant increases over interval masking. (d) Attention shares in two example groups, dark where the action is performed. (right) Groups on the mixed split with every action realized or at least one never appearing.}
  \label{fig:analysis}
  \vspace{-1em}
\end{figure*}

\section{Related work}
\label{sec:related}
\smallskip\noindent\textbf{Multi-event and temporally controlled generation.}
Most video diffusion transformers contextualize the whole prompt in one pass with a bidirectional text encoder such as T5 or umT5~\citep{raffel2020exploring,chung2023unimax}, and every frame attends to the result regardless of the moment it depicts.
Early multi-event methods generate the video one event at a time, either autoregressively from a sequence of prompts~\citep{villegas2023phenaki} or by connecting separately generated clips~\citep{Cai2024DiTCtrlEA,Oh2023MEVGMV}, which can break the continuity of subjects and scenes.
Recent methods generate the whole video in one pass and bind each part of the prompt to a time interval, either by training with timestamped or separately encoded captions~\citep{wu2025mint,shu2026tie,Girish2025AlcheMinTFT} or by modulating the attention of a pretrained model at inference~\citep{ICLR2026_64273027,Xu_2026_CVPR,chen2026prompt,Schiber2025TempoControlTA}.
These methods decide when each part of the prompt is read.
\method keeps interval masking as the temporal binding and addresses the actions of an event that are still omitted.

\smallskip\noindent\textbf{Omission and binding in compositional generation.}
Text-to-image models also drop or misbind content when a prompt describes several things~\citep{Feng2022TrainingFreeSD}.
Attention-based methods update the latent or the initial noise so that neglected concepts gain attention and different concepts attend to separate regions~\citep{Chefer2023AttendandExciteAS,li2023divide,agarwal2023astar,Rassin2023LinguisticBI}, building on analyses of cross-attention maps~\citep{hertz2023prompttoprompt}.
Text-side methods trace the failure to entities that share information in the embedding, and merge or orthogonalize their tokens~\citep{Chen2024ACI,Hu2024TokenMF,Seo2025GeometricalPO}.
Closest to our analysis, \citet{Baek2026DiagnosingAC} diagnose concept omission in multimodal diffusion transformers, and 1Prompt1Story~\citep{Liu2025OnePromptOneStoryFC} suppresses the descriptions of other images within one prompt, a setting close to the mixing between events that we analyze.
These works and compositional methods for video~\citep{tian2024videotetris,Yang2024CompositionalVG} bind an object or attribute to an entity once for the whole output, or bind different actions to different subjects, whereas \method binds several actions to one subject, changes the binding from one event to the next, and supports these actions jointly at their subject.

\smallskip\noindent\textbf{Evaluating video generation.}
Existing benchmarks score visual quality and prompt alignment~\citep{huang2023vbench,Zheng2025VBench20AV}, the completion of consecutive events or of a described change~\citep{Wang_2025_CVPR,feng2025tcbench}, or the binding of actions to subjects~\citep{sun2025t2v}.
None of them specifies an interval for each action or checks who performs it and for how long, so an action omitted within a correctly timed event remains undetected.
\bench does both with a vision-language judge~\citep{zheng2023judging,yang2025qwen3} validated against human annotators.

\section{Analysis of concurrent action omission}
\label{sec:analysis}
We examine why requested actions are still omitted under temporal binding, with videos generated by Wan2.2 TI2V-5B~\citep{wan2025wan} in the image-to-video setting from the same prompts and initial noise across conditions (Appendix~A).
\subsection{Problem setup}
\label{sec:setup}
A prompt for video generation specifies a set of actions, each performed by a subject, possibly on an object, over a time interval. Several actions of the same subject may be requested over the same period, and they should then be performed concurrently. The set of actions requested of a subject changes only when one of them begins or ends. We therefore group the actions of each subject into events. We first define an \textit{event} as $e_k=(s_k,\mathcal{A}_k,\tau_k)$, consisting of a subject $s_k$, the set $\mathcal{A}_k$ of actions requested of it simultaneously, and a maximal interval $\tau_k$ over which this set does not change. This formulation is inspired by person-centric and temporally dense action annotation~\citep{gu2018ava,yeung2018every}. The actions in $\mathcal{A}_k$ are therefore co-required throughout $\tau_k$. 

An action is \emph{realized} when its designated subject performs it over at least $70\%$ of its interval, and it is omitted otherwise. We call an omitted action \emph{absent} when it does not appear in its interval and \emph{partial} when it appears but falls short of this coverage, and we count the actions performed by another subject separately. The omission rate is the fraction of omitted actions in a prompt, averaged over prompts (Sec.~\ref{sec:eval}), and the order of events is measured by the StoryEval protocol~\citep{Wang_2025_CVPR}. Our analysis uses the two splits of \bench, a mixed split of $54$ prompts whose events contain concurrent actions and a sequential split of $30$ prompts of consecutive events. It also uses $20$ single-event prompts in which one subject is asked to perform several actions at the same time and no other event is present (Appendix~B).

\subsection{Temporal binding on concurrent actions}
\label{sec:binding}
We compare the backbone with TS-Attn \citep{ICLR2026_64273027}, SwitchCraft \citep{Xu_2026_CVPR}, and our interval masking, which hides from each frame only the verbs of the actions not requested at that time.
We call a difference significant when the $95\%$ confidence interval of its paired difference over prompts excludes zero (Appendix~E). Under the three methods, most requested actions on the mixed split are still omitted, far more than on the sequential split (Fig.~\ref{fig:analysis}(a), Appendix~E). Only interval masking has a significant effect. It lowers the omission rate on the mixed split and leaves fewer actions absent on the sequential split. On the mixed split, however, a third of the requested actions still never appear. We therefore use interval masking as the temporal binding hereafter. Partial actions, in contrast, do not decrease significantly under any method (Appendix~E). This suggests that appearing and being sustained are distinct failures. Since an action has to appear before it can be sustained, we next examine why requested actions never appear.

\subsection{Inter-event interference}
\label{sec:inter}
Interval masking decides which verbs each frame reads, but every token it lets through is produced by encoding the entire prompt at once.  We therefore examine how the actions of other events enter the encoded prompt, using the text encoders of our backbones, umT5~\citep{chung2023unimax} in Wan2.2 and T5~\citep{raffel2020exploring} in CogVideoX. We encode a target event once with the actions of the other events present and once with neutral words in their place. Relative to the encoding with those actions hidden, the actions of the target event move further in the first case, with a median distance of $0.233$ against $0.127$ for umT5, and the same holds for T5 (Appendix~F). The other events thus change the encoding of an event beyond the effect of added text.

Interval masking never hides the subject, so every frame reads the same encoded token of a subject, whichever of its events is current. In both encoders, the first mention of a subject attends to the verbs of its other events as much as to those of its current event, while it attends less to the verbs of other subjects (Fig.~\ref{fig:analysis}(b), Appendix~F). The encoded subject thus reflects who acts but not which of its events is current.

A direct way to remove this mixing is to isolate events inside the encoder. On top of interval masking, the tokens of each event attend only to their own event and to the shared description, and the shared description, including the subject, attends to no action. Absent actions then rise significantly on both splits (Fig.~\ref{fig:analysis}(c), Table~S9 in Appendix~E). A relaxed version that lets the shared description attend to every action raises them less, but still significantly. The increase comes from the context removed from the other tokens rather than from the subject token (Appendix~E). The mixing should therefore be handled without cutting the context shared across events, by anchoring each subject to its current event.

\subsection{Intra-event action competition}
\label{sec:intra}
The actions of an event share one subject and one interval, so interval masking does not separate them. The mixed split contains $249$ groups of two or more actions requested together of one subject (Appendix~G). With the backbone, every action is realized in only $14.9\%$ of these groups, and at least one action never appears in $52.2\%$ (Fig.~\ref{fig:analysis}(d), bottom). We therefore examine how the video attends to the actions requested together.

For an action $a$ of subject $s_a$ at latent frame $f$, let $V_{a,f}(x)$ be the cross-attention from location $x$ to the verb tokens of $a$, and let $\hat S_{s,f}(x)$ be the attention to the subject normalized to a maximum of one within the frame. We measure the subject-anchored support $q_{a,f}=\max_{x}\hat S_{s_a,f}(x)\,V_{a,f}(x)$, which is large only when the action is attended to where its subject is. On the single-event prompts, an action requested together with others retains $0.78$ of the support it receives when requested alone (Appendix~G).

We next look at how the support is divided within a group. Fig.~\ref{fig:analysis}(d) shows how the support is divided in two example groups, where the share of an action is its support divided by the sum over the actions of its group (Appendix~G). In the first, a soldier is asked to keep his hands behind his head while stepping backward. Stepping backward holds the smaller share at every frame and never appears. In the second, a man is asked to write something down while scratching his head. Writing stops at the frames where its share falls, and scratching his head never appears.

The actions of a group are thus seldom realized together, and an action requested together with others receives less support than when it is requested alone. This motivates supporting the actions requested together jointly at the location of their subject. Our method updates the latent in the direction that raises this support (Sec.~\ref{sec:method}). With a random direction of the same size, absent actions rise by $5.2$ points over the two splits combined (Appendix~F).

\begin{figure*}[t]
  \centering
  \includegraphics[width=\linewidth]{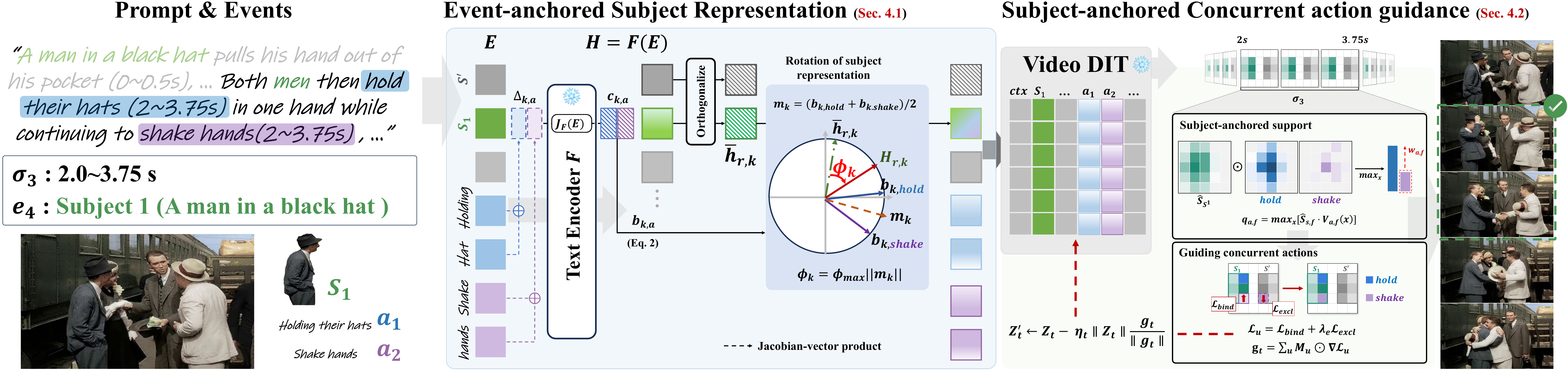}
  \vspace{-1em}
  \caption{\textbf{Overview of CoRAct.} In segment $\sigma_3$, the man in the black hat ($S_1$) holds his hat and shakes hands ($e_4$). \textbf{Text side (middle).} The tokens of the two subjects are orthogonalized, and his token is rotated toward the average of the directions in which the two actions would move it, each obtained by a Jacobian-vector product of the frozen text encoder. \textbf{Attention side (right).} At early denoising steps, the latent of $\sigma_3$ is updated so that both actions are attended to at his location, with emphasis on the least attended action and frames, while attention to them at the other subject ($S_2$) is suppressed. The prompt is abbreviated for display, and the full prompt is encoded at once.}

  \label{fig:overview}
\end{figure*}

\section{Method}
\label{sec:method}
\method meets the two requirements of Sec.~\ref{sec:analysis} in the text representation (Sec.~\ref{sec:method_text}) and in video-text attention (Sec.~\ref{sec:method_attn}), without training or rewriting the prompt (Fig.~\ref{fig:overview}).

\subsection{Event-anchored subject representation}
\label{sec:method_text}
\smallskip\noindent\textbf{The subject as the anchor.}
Let $E\in\mathbb{R}^{L\times D}$ be the input embeddings of the $L$ prompt tokens and $F(\cdot)$ the text encoder, so that $H=F(E)$ holds one row per token. For event $e_k$, let $p_k$ be the position of the mention through which its actions refer to $s_k$, namely the head noun of the subject phrase or a pronoun, and let $h_k=H_{p_k}$ be its row. We denote by $\mathcal{T}_{k,a}$ the positions of the verb and object tokens of action $a\in\mathcal{A}_k$. When a prompt contains several subjects, we first orthogonalize the rows of different subjects~\citep{Seo2025GeometricalPO}, so that anchoring one subject to its actions does not pull another subject toward them, and denote the result by $\bar h_k$ with direction $\hat h_k=\bar h_k/\|\bar h_k\|$.

\smallskip\noindent\textbf{Action direction from the text encoder.}
Isolating events inside the encoder makes more actions never appear (Sec.~\ref{sec:inter}), so we derive the direction of each action within the jointly encoded prompt. For each action $a$, we place the input embeddings of its verb and object tokens on the input row of its subject as a virtual perturbation and read the encoder response on the same row through a Jacobian-vector product, which is the directional derivative of $F$ at $E$,
\begin{equation}
\begin{aligned}
c_{k,a}&=\bigl[J_F(E)\,\Delta_{k,a}\bigr]_{p_k},\\
(\Delta_{k,a})_i&=\begin{cases}\sum_{j\in\mathcal{T}_{k,a}}E_j,& i=p_k,\\ 0,&i\neq p_k.\end{cases}
\end{aligned}
\label{eq:jvp}
\end{equation}
Evaluated at the original prompt, the response keeps the context that the prompt shares across events. We use this response as a local direction not as an estimate of the change caused by adding these embeddings in full (Appendix~F). Unlike token merging for images~\citep{Hu2024TokenMF}, which sums attribute embeddings into an object token once, this direction follows the response of the encoder and differs from one event to the next. We keep only the component orthogonal to the subject, $d_{k,a}=c_{k,a}-\langle c_{k,a},\hat h_k\rangle\,\hat h_k$, and bound its magnitude so that a weak response is not amplified,
\begin{equation}
b_{k,a}=\frac{d_{k,a}}{\sqrt{\|d_{k,a}\|^2+(\rho\|\bar h_k\|)^2}},
\label{eq:bound}
\end{equation}
so that every $b_{k,a}$ is orthogonal to $\hat h_k$ and shorter than one. Neither the action tokens nor the subject are changed at this point, since $b_{k,a}$ only indicates the direction in which action $a$ would move the subject.

\smallskip\noindent\textbf{Rotation toward the current event.}
Since the events of different subjects begin and end at different times, we partition the latent frames into segments $\{\sigma_u\}$ at the boundaries of all intervals, so that every subject stays in one event within a segment. The directions of the co-required actions of event $e_k$ are averaged into a single direction $m_k=|\mathcal{A}_k|^{-1}\sum_{a\in\mathcal{A}_k}b_{k,a}$ rather than applied to separate rows, since they already compete for attention at the location of their subject (Sec.~\ref{sec:intra}). Since every direction is bounded before averaging, no single action dominates $m_k$, the length of $m_k$ grows with the agreement of the directions, and $m_k$ remains orthogonal to $\hat h_k$. Starting from a fresh copy of $H$ in every segment, so that no segment inherits the actions of another, we rotate the subject of every event whose interval contains $\sigma_u$ toward $m_k$ while preserving its norm,
\begin{equation}
\begin{aligned}
H^{(u)}_{p_k}&=\|\bar h_k\|\Bigl(\cos\phi_k\,\hat h_k+\sin\phi_k\,\frac{m_k}{\|m_k\|}\Bigr),\\
\phi_k&=\phi_{\max}\|m_k\|.
\end{aligned}
\label{eq:rotate}
\end{equation}
Actions pulling in a common direction thus rotate the subject by up to $\phi_{\max}$, while disagreeing directions leave it close to the original. The frames of $\sigma_u$ attend to $H^{(u)}$ with the verbs of inactive actions hidden by interval masking, so that each frame reads a subject turned toward the actions of its current event.

\subsection{Concurrent action Guidance}
\label{sec:method_attn}
Sec.~\ref{sec:intra} shows that co-required actions divide the subject-anchored support at the location of their subject, and that they are seldom all realized. We therefore raise the support of the co-required actions of each subject together, with most weight on the action and the frames in which it is weakest.

\smallskip\noindent\textbf{Subject-anchored support.}
For segment $\sigma_u$, let $\mathcal{F}_u$ be its latent frames, excluding the conditioning frame in image-to-video generation, and $\mathcal{A}_{u,s}$ the actions of subject $s$ active in $\sigma_u$.
During sampling we compute the subject-anchored support $q_{a,f}$ of Sec.~\ref{sec:intra} for every $a\in\mathcal{A}_{u,s}$ and every $f\in\mathcal{F}_u$.
The verb and subject maps are averaged over tokens, heads, and the guided blocks and smoothed spatially.
The subject map includes the rows rotated in Sec.~\ref{sec:method_text} and is detached, so that guidance moves the action toward the subject rather than the subject toward the action.

\smallskip\noindent\textbf{Guiding concurrent actions.}
We raise the support of the co-required actions of each subject over the segment,
\begin{equation}
\mathcal{L}_{\text{bind}}=\sum_{s}\sum_{a\in\mathcal{A}_{u,s}}\frac{v_a}{|\mathcal{W}_a|}\sum_{f\in\mathcal{W}_a}-\log q_{a,f},
\label{eq:bind}
\end{equation}
where $\mathcal{W}_a$ is the set of $\lceil\alpha|\mathcal{F}_u|\rceil$ frames in which $a$ has the least support, and $v_a$ is a soft minimum over the actions of $s$ (Appendix~I).
Both are detached.
The soft minimum puts most weight on the action with the least support, and $\mathcal{W}_a$ excludes the frames in which the action already has the most support.
Since $\mathcal{W}_a$ always holds the weakest frames of an action, the same objective covers an action with little support in every frame and an action with little support in only some frames.

To keep an action on its own subject when a prompt has several subjects, we suppress its attention at the location of every other subject, including subjects without an action in the segment, relative to its own support,
\begin{equation}
\mathcal{L}_{\text{excl}}=\sum_{a}\sum_{s'\neq s_a}\frac{1}{|\mathcal{F}_u|}\sum_{f\in\mathcal{F}_u}\frac{\max_x\hat S_{s',f}(x)V_{a,f}(x)}{q_{a,f}}.
\label{eq:excl}
\end{equation}
After each denoising step $t$ in a set $\mathcal{S}$ of early steps, we backpropagate $\mathcal{L}_{\text{bind}}+\lambda_e\mathcal{L}_{\text{excl}}$ of each segment and keep its gradient only on the frames of that segment, so that the guidance of one event does not alter the frames of another.
We smooth the gradient along time within each segment into $\tilde g$ and update the latent by a fixed fraction of its norm,
\begin{equation}
z_t\leftarrow z_t-\eta\,\gamma_t\,\|z_t\|\,\frac{\tilde g}{\|\tilde g\|},
\label{eq:update}
\end{equation}
where $\gamma_t$ decays linearly over $\mathcal{S}$.
Attention guidance for images recovers a neglected concept in a single image~\citep{Chefer2023AttendandExciteAS}, and TS-Attn strengthens all actions of an event together~\citep{ICLR2026_64273027}, whereas our objective puts most weight on the least supported action of each subject at the frames in which it is weakest, and only where its subject is.
The set $\mathcal{S}$, the other hyperparameters, and the correction for multistep solvers are given in Appendix~I.

\section{Experiments}
\label{sec:experiments}
 \subsection{Setup}
\label{sec:eval}
 \noindent\textbf{Benchmarks.}
We evaluate on the $84$ prompts of our benchmark, $54$ in the mixed split and $30$ in the sequential split collected from the results of MinT~\citep{wu2025mint} (Appendix~A).

\smallskip\noindent\textbf{Backbones and baselines.}
We apply CoRAct to CogVideoX1.5-5B~\citep{cogvideox}, Wan2.2 TI2V-5B, and Wan2.2 A14B~\citep{wan2025wan} in both image-to-video and text-to-video generation, and compare it with the backbones and with the training-free methods TS-Attn~\citep{ICLR2026_64273027} and SwitchCraft~\citep{Xu_2026_CVPR}. TIE~\citep{shu2026tie}, which is trained with event timestamps, is available for Wan2.2 TI2V-5B only, and MinT~\citep{wu2025mint} is not included since its weights are not public. All methods share the prompt, initial noise, and sampling settings of each backbone (Appendix~A).

\begin{table*}[t]
\centering
\caption{Quantitative comparison on the two splits of our benchmark, \bench. OM is the omission rate. OM$_\text{P}$ counts only the actions that never appear, and OM$_\text{S}$ adds those performed by another subject. Overall OM$_\text{P}$ and OM are computed over all 84 prompts in both modes. $^{\dagger}$TIE is trained with event timestamps and is shown separately from the training-free methods. \textbf{Bold} and \underline{underline} mark the best and second best among the training-free methods.}
\label{tab:main}
\setlength{\tabcolsep}{2.8pt}
\resizebox{\linewidth}{!}{%
\begin{tabular}{l ccccc cccc c ccccc cccc c cc}
\toprule
 & \multicolumn{9}{c}{Image-to-video} & & \multicolumn{9}{c}{Text-to-video} & & \multicolumn{2}{c}{Overall} \\
\cmidrule(lr){2-10}\cmidrule(lr){12-20}\cmidrule(lr){22-23}
 & \multicolumn{5}{c}{Ours (mixed)} & \multicolumn{4}{c}{Ours (seq.)} & & \multicolumn{5}{c}{Ours (mixed)} & \multicolumn{4}{c}{Ours (seq.)} & & & \\
\cmidrule(lr){2-6}\cmidrule(lr){7-10}\cmidrule(lr){12-16}\cmidrule(lr){17-20}
Method & OM$_\text{P}$$\downarrow$ & OM$_\text{S}$$\downarrow$ & OM$\downarrow$ & Order$\uparrow$ & VQ$\uparrow$ & OM$_\text{P}$$\downarrow$ & OM$\downarrow$ & Order$\uparrow$ & VQ$\uparrow$ & & OM$_\text{P}$$\downarrow$ & OM$_\text{S}$$\downarrow$ & OM$\downarrow$ & Order$\uparrow$ & VQ$\uparrow$ & OM$_\text{P}$$\downarrow$ & OM$\downarrow$ & Order$\uparrow$ & VQ$\uparrow$ & & OM$_\text{P}$$\downarrow$ & OM$\downarrow$ \\
\midrule
\multicolumn{23}{l}{\textbf{Wan2.2 TI2V-5B}} \\[1pt]
Backbone~\citep{wan2025wan} & 36.8 & 37.8 & 68.9 & .178 & \underline{.705} & 30.1 & 43.1 & \underline{.420} & \underline{.725} &  & \underline{38.6} & \underline{39.0} & 69.4 & \underline{.222} & \textbf{.707} & 38.3 & 49.1 & .277 & \underline{.699} &  & 36.5 & 60.9 \\
TS-Attn~\citep{ICLR2026_64273027} & \underline{35.7} & \underline{36.2} & \underline{64.3} & \underline{.195} & \textbf{.712} & 28.9 & 41.6 & .414 & \textbf{.726} &  & 38.9 & 39.5 & 67.7 & .199 & \textbf{.707} & \underline{36.3} & \underline{45.0} & \underline{.304} & \textbf{.702} &  & \underline{35.6} & \underline{57.9} \\
SwitchCraft~\citep{Xu_2026_CVPR} & 36.4 & 37.3 & 66.6 & .150 & .703 & \underline{26.9} & \underline{37.7} & .405 & .718 &  & 43.4 & 43.8 & \underline{66.6} & .158 & .694 & 40.4 & 52.7 & .183 & .669 &  & 37.7 & 59.0 \\
\rowcolor{oursgray}CoRAct {\scriptsize (ours)} & \textbf{27.1} & \textbf{27.3} & \textbf{61.8} & \textbf{.221} & .703 & \textbf{22.5} & \textbf{33.8} & \textbf{.472} & .711 &  & \textbf{36.2} & \textbf{37.2} & \textbf{61.8} & \textbf{.242} & \underline{.700} & \textbf{27.0} & \textbf{41.3} & \textbf{.336} & .682 &  & \textbf{29.2} & \textbf{53.1} \\
\cmidrule(lr){2-23}
TIE$^{\dagger}$~\citep{shu2026tie} & 23.2 & 24.1 & 64.1 & .285 & .691 & 31.2 & 51.2 & .407 & .693 &  & 31.3 & 32.1 & 72.2 & .295 & .652 & 41.6 & 58.4 & .284 & .628 &  & 30.5 & 63.4 \\
\midrule
\addlinespace[2pt]
\multicolumn{23}{l}{\textbf{Wan2.2 A14B}} \\[1pt]
Backbone~\citep{wan2025wan} & 13.6 & 13.6 & 64.6 & \underline{.428} & \textbf{.723} & 23.1 & 44.5 & .502 & \underline{.762} &  & 13.8 & \underline{15.3} & 61.7 & .378 & \textbf{.763} & 17.6 & 41.0 & .514 & \textbf{.769} &  & 16.1 & 55.9 \\
TS-Attn~\citep{ICLR2026_64273027} & 14.6 & 14.8 & 65.7 & .403 & .713 & 20.9 & 44.7 & .503 & .760 &  & 14.7 & 16.1 & 60.9 & .379 & .760 & \underline{15.8} & \textbf{36.3} & \underline{.581} & .762 &  & 16.0 & 55.2 \\
SwitchCraft~\citep{Xu_2026_CVPR} & \underline{12.1} & \underline{12.3} & \underline{61.5} & .425 & \underline{.718} & \underline{19.1} & \underline{40.0} & \underline{.520} & .761 &  & \textbf{8.3} & \textbf{9.2} & \textbf{57.2} & \textbf{.501} & \underline{.761} & \textbf{12.2} & \underline{39.9} & \textbf{.666} & \underline{.765} &  & \textbf{12.1} & \underline{52.4} \\
\rowcolor{oursgray}CoRAct {\scriptsize (ours)} & \textbf{10.1} & \textbf{10.4} & \textbf{59.0} & \textbf{.470} & \textbf{.723} & \textbf{18.3} & \textbf{38.4} & \textbf{.548} & \textbf{.764} &  & \underline{8.6} & \textbf{9.2} & \underline{57.5} & \underline{.495} & .756 & 17.5 & 43.9 & .559 & .753 &  & \underline{12.4} & \textbf{52.1} \\
\midrule
\addlinespace[2pt]
\multicolumn{23}{l}{\textbf{CogVideoX1.5-5B}} \\[1pt]
Backbone~\citep{cogvideox} & 47.2 & 47.7 & \underline{70.6} & \underline{.152} & \textbf{.693} & \underline{38.8} & 57.1 & .324 & \textbf{.738} &  & 52.3 & \underline{53.8} & 76.9 & .082 & \underline{.644} & \underline{48.6} & \underline{62.0} & .239 & \textbf{.679} &  & 47.6 & 68.7 \\
TS-Attn~\citep{ICLR2026_64273027} & \underline{43.6} & \underline{44.0} & 72.1 & \textbf{.171} & .658 & 39.6 & \underline{54.8} & \underline{.366} & \underline{.707} &  & \underline{51.4} & \textbf{52.0} & \underline{75.3} & .097 & \textbf{.647} & 51.3 & 63.7 & \textbf{.352} & \underline{.670} &  & \underline{46.8} & \underline{68.5} \\
SwitchCraft~\citep{Xu_2026_CVPR} & 47.4 & 47.9 & 72.2 & .093 & .659 & 41.8 & 56.3 & .261 & .705 &  & 57.0 & 58.5 & 82.8 & \underline{.101} & .619 & \textbf{46.9} & \textbf{61.6} & \underline{.272} & .650 &  & 49.4 & 70.9 \\
\rowcolor{oursgray}CoRAct {\scriptsize (ours)} & \textbf{43.4} & \textbf{43.6} & \textbf{70.3} & .113 & \underline{.663} & \textbf{34.4} & \textbf{49.5} & \textbf{.380} & .687 &  & \textbf{50.3} & \textbf{52.0} & \textbf{74.8} & \textbf{.149} & .626 & 55.1 & 63.5 & .169 & .624 &  & \textbf{46.1} & \textbf{66.8} \\
\bottomrule
\end{tabular}}
\end{table*}

\smallskip\noindent\textbf{Evaluation.}
We measure visual quality (VQ) with four quality dimensions of VBench~\citep{huang2023vbench,Zheng2025VBench20AV} and the order of events (Order) with StoryEval~\citep{Wang_2025_CVPR}.
Neither checks who performs each action and for how long, so an action omitted within a correctly timed event goes undetected (Appendix~D).
We therefore judge every action within its own interval with Qwen3.8-27B~\citep{yang2025qwen3}, which reports whether the action is performed, by whom, and over which frames (Appendix~C).
An action is realized when its designated subject performs it over at least $\theta=0.7$ of its interval.
We report OM$_\text{P}$, the fraction of requested actions that never appear, OM$_\text{S}$, which adds those performed by another subject, and the omission rate (OM), which further adds those that appear for less than $\theta$ of their interval, so that OM is the fraction of requested actions that are not realized.
To validate this protocol, $42$ annotators judged the outputs of CoRAct and the baselines~\citep{ICLR2026_64273027,Xu_2026_CVPR,shu2026tie} with the questions of the judge, marking for every requested action whether it appears in its interval, whether its designated subject performs it, and over which frames.
This gives $2{,}252$ annotations of $260$ actions, and the annotators also chose a preferred video for each prompt (Appendix~C).

\subsection{Quantitative results}
\label{sec:main_results}
As shown in Table~\ref{tab:main}, CoRAct has the lowest overall omission rate among the training-free methods on every backbone, and the lowest overall OM$_\text{P}$ on Wan2.2 TI2V-5B and CogVideoX1.5-5B.
It lowers OM$_\text{P}$ of every backbone by $7.3$, $3.7$, and $1.5$ points, whereas TS-Attn lowers it by at most $0.9$ and SwitchCraft raises it on two of the three backbones.
This supports the finding of Sec.~\ref{sec:analysis} that timing alone does not make the co-required actions of an event appear, and that anchoring each subject to its current event and supporting its co-required actions together at its location does.
Without training, CoRAct also outperforms TIE in overall OM$_\text{P}$ and omission rate ($29.2$ and $53.1$ vs.\ $30.5$ and $63.4$).
Human judgment agrees with these results. The judge ranks the methods by absent actions in the same order as the annotators, and under human judgment CoRAct leaves $16.8\%$ of the requested actions absent, against $29.4\%$ for SwitchCraft and $37.8\%$ for TS-Attn (Sec.~\ref{sec:eval_abl_anl}, Appendix~C).

\begin{table}[t]
\centering
\caption{Component ablation on Wan2.2 TI2V-5B (image-to-video, 84 prompts of both splits). OM is the omission rate (\%), OM$_\text{P}$ counts only the actions that never appear, and Order is the StoryEval score. Best in \textbf{bold}.}
\label{tab:ablation}
\resizebox{\columnwidth}{!}{%
\begin{tabular}{lccc}
\toprule
Configuration & OM $\downarrow$ & OM$_\text{P}$ (absent) $\downarrow$ & Order $\uparrow$ \\
\midrule 
Backbone & 59.7 & 34.4 & .264 \\
Masking & 54.1 & 28.3 & .275 \\
Masking + text-side edit & 55.3 & 29.7 & .307 \\
Masking + guidance & 56.0 & 26.6 & .281 \\
\rowcolor{oursgray}Ours (CoRAct) & \textbf{51.8} & \textbf{25.5} & \textbf{.311} \\
\bottomrule
\end{tabular}%
}
\end{table}

\begin{table}[t]
\centering
\caption{Generalization of CoRAct to SANA-Video 2.0 (decoder-only text encoder) and LongLive (autoregressive) over 84 prompts. Metrics follow Table~\ref{tab:main}, and the best per backbone is in \textbf{bold}.}
\label{tab:other_backbones}
\resizebox{\columnwidth}{!}{%
\begin{tabular}{lccc}
\toprule
Configuration & OM $\downarrow$ & OM$_\text{P}$ (absent) $\downarrow$ & Order $\uparrow$ \\
\midrule
SANA-Video 2.0 & 66.6 & 50.7 & .139 \\
\quad + Masking & \textbf{64.1} & 49.5 & .169 \\
\rowcolor{oursgray}\quad + Ours (CoRAct) & 64.3 & \textbf{48.2} & \textbf{.178} \\
\midrule
LongLive (autoregressive) & 61.5 & 42.1 & .205 \\
\quad + Masking & 60.2 & 39.3 & .198 \\
\rowcolor{oursgray}\quad + Ours (CoRAct) & \textbf{57.1} & \textbf{34.5} & \textbf{.283} \\
\bottomrule
\end{tabular}%
}
\end{table}

\begin{figure*}[t]
  \centering
  \includegraphics[width=1.0\linewidth]{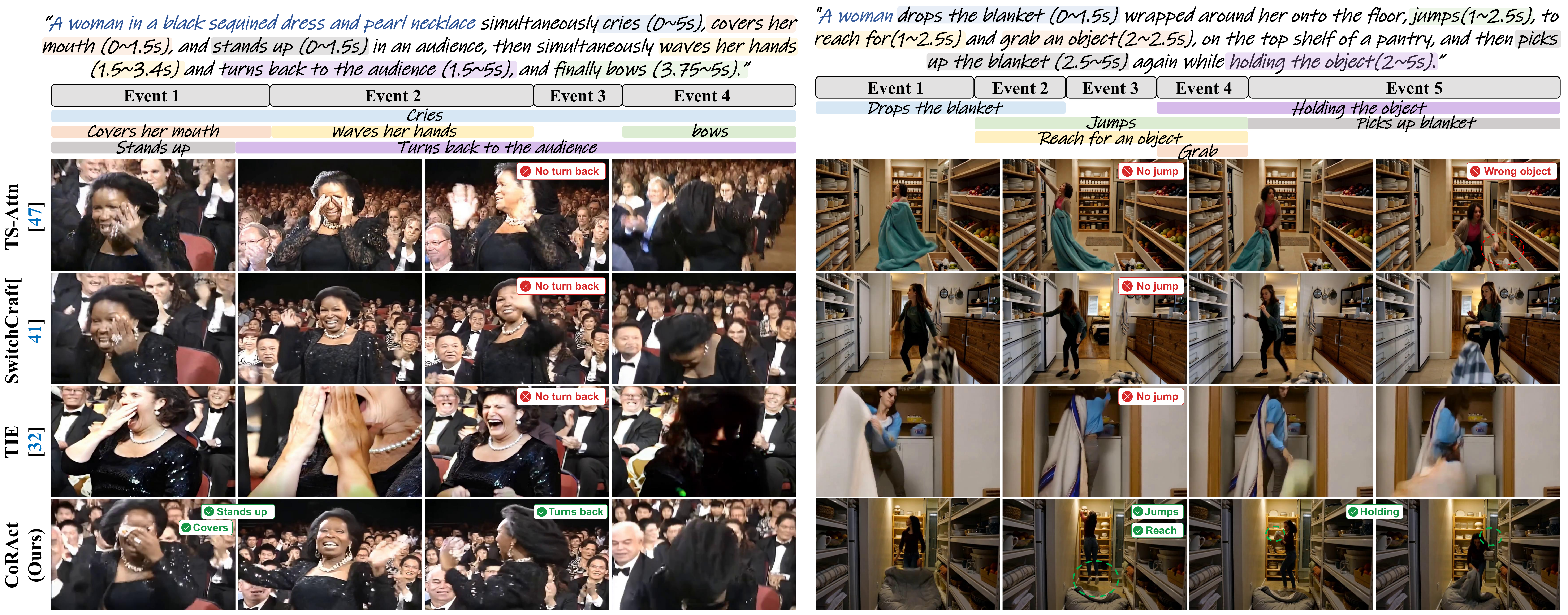}
  \caption{\textbf{Qualitative comparison} in image-to-video (left) and text-to-video (right) generation. Prompts are abbreviated for display, and the bars show the requested interval of each action. Only CoRAct performs every requested action of the woman on the left, and on the right it makes the woman jump to grab an object on the top shelf and then pick up the blanket while holding the object.}
  \label{fig:qual}
\end{figure*}

\subsection{Qualitative results}
\label{sec:qual}
Fig.~\ref{fig:qual} compares the methods on two prompts. In image-to-video generation (left), CoRAct lets the woman cover her mouth while standing up, then turn back to the audience while waving, and finally bow. The three baselines keep her facing the camera instead of turning back, and TIE also does not show her waving. In text-to-video generation (right), CoRAct shows the woman dropping the blanket, jumping to reach and grab an object on the top shelf, and then picking up the blanket while holding the object. The baselines show her reaching for the shelf without jumping, and TS-Attn then has her take another object from a drawer. This shows that our concurrent action guidance contributes to realizing the co-required actions of a subject together. Further results are given in Appendix~K.

\subsection{Ablation and analysis}
\label{sec:eval_abl_anl}
\smallskip\noindent\textbf{Component ablation.}
Table~\ref{tab:ablation} adds the components of CoRAct in turn on Wan2.2 TI2V-5B, with interval masking applied in every row except the backbone.
Interval masking lowers the omission rate from $59.7$ to $54.1$, but $28.3\%$ of the requested actions still never appear, as in Sec.~\ref{sec:binding}.
The attention-side component alone lowers OM$_\text{P}$ to $26.6$ by raising the support of the co-required actions at their subject, but the omission rate rises to $56.0$, since the subject it supports still carries the actions of its other events.
The text-side component alone does not lower OM$_\text{P}$, but raises the order of events from $.275$ to $.307$, in line with its role of anchoring each subject to its current event.
With both sides, CoRAct is best on all three measures, with an omission rate of $51.8$, OM$_\text{P}$ of $25.5$, $2.8$ points below interval masking, and an order of $.311$.
Adding the text-side component to the attention-side component lowers the omission rate by $4.2$ points, so the actions that the guidance makes appear are realized in their own interval once the subject is anchored to its current event.

\smallskip\noindent\textbf{Extension to other backbones.}
We apply CoRAct to two backbones that differ from Wan2.2 and CogVideoX in text encoding or temporal generation (Table~\ref{tab:other_backbones}, Appendix~I): SANA-Video 2.0~\cite{chen2026sanavideo20}, which replaces bidirectional encoders with a decoder-only language model while denoising all frames jointly, and LongLive~\cite{ICLR2026_91a1610c}, an autoregressive model that generates video chunk by chunk rather than all frames at once.
Both still leave many requested actions absent ($50.7\%$ and $42.1\%$), showing that concurrent action omission is not specific to bidirectional text encoders or full-sequence denoising.
On LongLive, interval masking lowers absent actions to $39.3\%$, and CoRAct further reduces them to $34.5\%$, achieving the lowest omission rate ($57.1$) and the highest event order ($.283$).
On SANA-Video 2.0, CoRAct likewise leaves the fewest actions absent ($48.2\%$) and achieves the highest order ($.178$), while keeping the overall omission rate comparable to interval masking.

\smallskip\noindent\textbf{Human evaluation.}
Our protocol judges each action with a vision-language model, so we compare its decisions with those of the human annotators (Sec.~\ref{sec:eval}, Appendix~C).
The judge agrees with an annotator on whether an action appears for $72.3\%$ of the actions, as often as two annotators agree with each other ($71.0\%$).
On whether an action is realized and over which frames, it agrees with an annotator for $60.8\%$ of the actions and $58.7\%$ of the frames, nearly as often as two annotators agree with each other ($63.9\%$ and $64.0\%$).
When the judge marks an action as absent, $79.1\%$ of the annotations of that action are also absent, and its absent rates over the $40$ videos have a rank correlation of $0.63$ with those of the annotators.
Under human judgment, the differences in absent actions between CoRAct and both SwitchCraft and TS-Attn are significant, and the annotators prefer the generated video of CoRAct in $49$ of $84$ choices, compared with $18$ for SwitchCraft and $15$ for TS-Attn.

\begin{table}[t]
\centering
\caption{Text-side updates of the subject token $h$ on Wan2.2 TI2V-5B. We add the encoder outputs of the current verbs (verb tokens) or the change of $h$ when they join its input (verb direction), or rotate $h$ toward that direction (ours). Bind is the share (\%) of the $554$ updated tokens closer in cosine to their current verbs than to the verbs of their other events. OM$_\mathrm{P}$, OM, and Order (StoryEval) are on the mixed split with the attention-side component.}
\label{tab:text_side}
\resizebox{\columnwidth}{!}{%
\begin{tabular}{lcccccc}
\toprule
Text-side update & $\|h'\|/\|h\|$ & $\cos(h',h)$ & Bind & OM$_\mathrm{P}$ $\downarrow$ & OM $\downarrow$ & Order $\uparrow$ \\
\midrule
None & 1.00 & 1.00 & 42 & 27.5 & 64.1 & .187 \\
Add the verb tokens & 6.32 & 0.45 & 95 & 32.1 & 67.1 & .185 \\
Add the verb direction & 3.50 & 0.42 & 73 & 31.1 & \textbf{61.1} & .186 \\
\rowcolor{oursgray}Ours (CoRAct) & 1.00 & 0.72 & 66 & \textbf{27.1} & 61.8 & \textbf{.221} \\
\bottomrule
\end{tabular}%
}
\end{table}
\smallskip\noindent\textbf{Text-side update.}
Sec.~\ref{sec:inter} shows that the encoded subject mixes its events, and only $42\%$ of subject tokens are closer to the verbs of their current event than to those of their other events (Bind, Table~\ref{tab:text_side}). Adding the verb tokens or the verb direction raises Bind to $95\%$ and $73\%$ but scales the token norm by 6.32 and 3.50, far beyond the 99th percentile of natural prompts (1.31 times the median), and keeps a cosine of only 0.45 and 0.42 with the original token. Both additions leave more actions absent than no update (32.1 and 31.1 against 27.5) and do not improve the order of events. The verb direction lowers the omission rate to 61.1 only through fewer partial actions, while leaving 3.6 more points of actions absent, and an action has to appear before it can be sustained (Sec.~\ref{sec:binding}). CoRAct rotates the subject toward the same direction while keeping its norm and a cosine of 0.72 with the original. It raises Bind to $66\%$ and, unlike the additions, lowers both absent actions and the omission rate relative to no update (27.1 and 61.8 against 27.5 and 64.1), while raising the order of events from .187 to .221.

\section{Conclusion}
\label{sec:conclusion}
Video diffusion models read a prompt that unfolds over time much as image models read a caption. Binding text to time tells each frame which event to read, yet once events contain concurrent actions, many requested actions still never appear or are not sustained. We traced the actions that never appear to two causes. In the text encoder, the subject that every frame reads mixes all its events, and in video-text attention, the actions requested of one subject at the same time compete at its location. CoRAct addresses both without training, anchoring each subject to its current event and supporting its co-required actions together within their interval. Across three backbones in image-to-video and text-to-video generation, it has the lowest overall omission rate among training-free methods and is the only one that significantly reduces the actions that never appear, which a human study confirms. Sustaining an action once it appears remains open for every method we evaluate, and we hope that our benchmark and protocol, which separate these two failures, help future work address it.

\section*{LLM Usage Statement}
We used Claude (Anthropic) as a writing and coding assistant to draft and revise text, check grammar and consistency, format LaTeX and figures, and write analysis scripts. The research ideas, method, experiments, and claims are the authors' own, and the authors verified all outputs and take full responsibility for the content.

{
    \small
    \bibliographystyle{ieeenat_fullname}
    \bibliography{main}
}

\clearpage

\end{document}